\pdfoutput=1
\documentclass[11pt]{article}
\usepackage[preprint]{coling}
\usepackage{times}
\usepackage{latexsym}
\usepackage[T1]{fontenc}
\usepackage[utf8]{inputenc}
\usepackage{microtype}
\usepackage{inconsolata}
\usepackage{graphicx}
\usepackage{pgfplots}
\pgfplotsset{compat=1.18}
\usepackage{url}
\usepackage{amsmath}
\usepackage{amssymb}
\usepackage{xcolor}
\definecolor{brickred}{RGB}{178,34,34}
\newif\ifshowrevisions
\showrevisionsfalse

\title{Measuring Rare Events with LLM Judges:\\ Challenges and Practical Mitigations}
\author{Sanket Bhat\thanks{Corresponding author: \texttt{sanobhat@amazon.com}} \\
  Amazon \And
  Taha Bahadori \\
  Amazon}

\begin{document}
\maketitle
\begin{abstract}
Large platforms use LLM judges and sampled human review to monitor rare events, but limited 
review budgets can make prevalence estimates hard to interpret. We study a common workflow that scores 
traffic and reviews samples of flagged and unflagged items, quantifying how sampling, annotation discrepancies, 
and judge performance affect weekly estimates and comparisons over time. In an illustrative base case, 
uncertainty about missed  events accounts for over 99\% of sampling variance, giving a 37\% relative standard 
error despite a million scored items, and nominal 95\% intervals cover prevalence only 26\% of the time. We 
examine three mitigations: allocating review using auxiliary classifier scores, pooling unflagged reviews 
across weeks, and intervals that account for unobserved misses. We highlight their benefits and limitations, 
helping practitioners plan review budgets and interpret rare-event metrics.
\end{abstract}

\section{Introduction}
\label{sec:introduction}
\begin{figure*}[t]
\centering
\includegraphics[width=\textwidth]{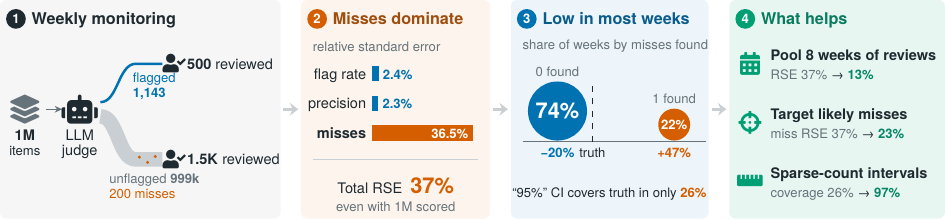}
\caption{Missed events dominate prevalence error; pooling, targeted review, and sparse-count intervals help.}
\label{fig:story}
\end{figure*}
Large platforms combine automated detection with sampled human review to estimate how often users encounter harmful content. 
Reported prevalence can be low: in Q2 2026, Meta estimated violent and graphic content accounted for $0.20$--$0.21\%$ of 
views on Facebook and $0.14$--$0.15\%$ on Instagram \citep{meta2026cser}, and YouTube estimated its violative view rate at 
$0.15$--$0.17\%$ \citep{youtube2026vvr}. Even such small proportions can represent substantial exposure at platform scale.

LLM judges make it feasible to score large traffic samples, but the human review needed to validate them may be limited
to a few hundred items per period. When an event of interest occurs in one item per thousand or fewer, how much do these 
reviews reveal about its prevalence?

We study a design that splits items into those the judge flags and those it does not, with humans
reviewing a random sample from each group. Prevalence is estimated by weighting each group's
confirmed event rate by its share of traffic. With representative samples and accurate labels, this
estimate is unbiased, yet a single period's estimate can be highly uncertain, and a nominal 95\%
interval may cover the true prevalence far less often.

The central difficulty is estimating events the judge misses. A small sample of unflagged items often
contains none, leaving misses unaccounted for; finding even one raises the estimate sharply, because
each reviewed item represents many unflagged items. Other uncertainties compound this scarcity: the
share of flagged items that are true events (precision) can shift with the traffic mix, judges and
reviewers may label ambiguous items inconsistently, and changes in either complicate comparisons
across periods.

We contribute an operational analysis of a standard stratified estimator in this sparse-miss
regime. The uncertainty from missed events dominates, even when a million items are scored
(Figure~\ref{fig:story}); annotation discrepancies add bias on top of this sampling error.
Pooling unflagged reviews across stable weeks and directing review toward likely misses reduce
this uncertainty, while intervals that account for unobserved misses restore coverage but can
remain wide. These findings motivate directing review toward missed events and checking
stability assumptions before interpreting weekly changes.

\section{Related Work}
\label{sec:related}

\paragraph{Judge reliability and human labels.}
LLM judges exhibit systematic biases
\citep{zheng2023judging,koo2024benchmarking} and
inconsistency across repeated evaluations
\citep{haldar2025rating}. 
Human judgments introduce another source of variation:
disagreement may reflect reasonable differences in
interpretation \citep{aroyo2015truth,uma2021learning,
plank2022problem}, and forced-choice elicitation can
affect judge validation \citep{guerdan2025validating}.
We define annotation discrepancies relative to a
specified adjudication protocol, without assuming
that it resolves all ambiguity.

\paragraph{Calibration and prediction-powered inference.}
Sensitivity--specificity correction originates in
screening-test prevalence estimation
\citep{rogan1978estimating}. \citet{lee2026correctly} account for calibration
uncertainty using true-positive and
true-negative examples. This differs from
monitoring workflows that sample flagged and
unflagged traffic, where true labels are
established only through review. Prediction-powered inference (PPI) combines predictions
with a correction estimated from human labels
\citep{angelopoulos2023prediction}. Extensions tune
the prediction weight \citep{angelopoulos2024ppiplus}
or stratify label collection
\citep{fisch2024stratified}. Related work examines statistical efficiency
\citep{chen2026efficient} and the sampling assumptions
underlying PPI \citep{song2026demystifying}. With binary judge outputs
defining the strata, the within-stratum prediction
correction reduces to the human-label mean. The
resulting stratum-weighted estimator is the one
we study in this paper.

\paragraph{Sparse counts and monitoring.}
Wald intervals can have coverage below their nominal level when event probabilities 
are close to zero or one \citep{brown2001interval}. MOVER methods combine
component intervals for functions of binomial
proportions \citep{zou2008construction,zou2009linear}.
Other work examines confidence in model rankings
\citep{stureborg2024confidence}, failure-rate
certification with imperfect judges
\citep{feng2026noisy}, and sequential inference using
prediction-powered e-values
\citep{csillag2025prediction}.
Our analysis focuses on how scarce missed-event
observations and annotation discrepancies affect
periodic prevalence estimates and their interpretation.

\section{Measurement Model}
\label{sec:setup}

\subsection{Per-period quantities}
Consider one monitoring period. Let $Z\in\{0,1\}$ denote
the true label and $\hat Z\in\{0,1\}$ the judge's
decision. Here, a positive label ($Z=1$) indicates a policy
violation under a specified adjudication protocol, 
and a negative label ($Z=0$) indicates a non-violation. 
For example, an item may be one assistant response and its
context. Items are sampled uniformly from traffic, not by views; we
condition on one judge run with fixed model and prompt.
Define
\begin{equation}
\begin{aligned}
 \theta&=\Pr(Z=1), &
 p&=\Pr(\hat Z=1),\\
 \pi&=\Pr(Z=1\mid\hat Z=1), &
 u&=\Pr(Z=1\mid\hat Z=0),\\
 r&=\Pr(\hat Z=1\mid Z=1), &
 f&=\Pr(\hat Z=1\mid Z=0).
\end{aligned}
\label{eq:quantities}
\end{equation}
Thus $\theta$ is prevalence, $p$ the flag rate,
$\pi$ precision, $u$ the false omission rate,
$r$ recall, and $f$ the false-positive rate.
Assuming $0<p<1$, prevalence decomposes into detected and missed events:

\begin{equation}
 \theta
 =\underbrace{p\pi}_{\theta r}
 +\underbrace{(1-p)u}_{\theta(1-r)}.
 \label{eq:decomp}
\end{equation}

\subsection{Observation model and estimator}
The judge scores $n$ randomly sampled traffic items
and flags $D$, giving $\hat p=D/n$. Human review
provides $m_+$ flagged and $m_-$ unflagged items,
with positive counts $K_+$ and $K_-$ respectively.

We target the period's superpopulation prevalence $\theta$,
treating scored items as i.i.d.\ draws. Reviews are selected
at random within the flagged and unflagged groups of the
scored batch, with fixed counts $m_+\le D$ and $m_-$.
Conditional on $D$, each reviewed item is positive with
probability $\pi$ or $u$, so the review counts are binomial
and independent of $\hat p$, even when a large share of
flagged items is reviewed. With accurate annotation,
\begin{equation}
  \begin{aligned}
    D&\sim\mathrm{Bin}(n,p),\\
    K_+&\sim\mathrm{Bin}(m_+,\pi),\quad
    K_-\sim\mathrm{Bin}(m_-,u).
   \end{aligned}
 \label{eq:model}
\end{equation}
The stratified estimator is
\begin{equation}
\begin{aligned}
 \hat\theta&=\hat p\hat\pi+(1-\hat p)\hat u,\\
 \hat\pi&=K_+/m_+,\qquad \hat u=K_-/m_-.
\end{aligned}
 \label{eq:s2}
\end{equation}

For fixed sample sizes $m_+,m_->0$, the independent sampling model gives
\begin{equation}
\begin{aligned}
\mathbb{E}[\hat\theta]
&=\mathbb{E}[\hat p\hat\pi]
  +\mathbb{E}[(1-\hat p)\hat u]\\
&=p\pi+(1-p)u=\theta.
\end{aligned}
\label{eq:unbiased}
\end{equation}
Thus, the estimator is unbiased under these assumptions.
Section~\ref{sec:challenges} examines its uncertainty
and the effects of annotation discrepancies.

\subsection{Base case}
We use a running example to illustrate how each
source of uncertainty contributes to a weekly prevalence
estimate. The values represent a rare-event setting
with a large scored sample and limited human review;
they are illustrative rather than drawn from
production data. For each one-week period, we set $\theta=10^{-3}$,
$r=0.80$, $\pi=0.70$, $n=10^6$, with
$m_+=500$ flagged and $m_-=1{,}500$ unflagged
items reviewed. The implied rates are
\begin{equation}
\begin{aligned}
 p&=\frac{\theta r}{\pi}
      \approx1.143\times10^{-3},\\
 f&=\frac{p-\theta r}{1-\theta}
      \approx3.432\times10^{-4},\\
 u&=\frac{\theta(1-r)}{1-p}
      \approx2.002\times10^{-4}.
\end{aligned}
 \label{eq:base}
\end{equation}
In a million items, about 1,000 are true positives. 
The judge flags 800 of them and misses the other 200. It also flags about 
343 of the 999,000 negative items, giving 1,143 flags in total. Thus about 
30\% of the flags are false positives, while only about 0.034\% of negative 
items are flagged.

\section{Sources of Uncertainty}
\label{sec:challenges}

We summarize estimation uncertainty by the \emph{relative standard error}
(RSE), $\mathrm{RSE}(\hat\theta)=\mathrm{SE}(\hat\theta)/\theta$,
which equals the coefficient of variation when $\hat\theta$ is unbiased. Absolute errors shrink with prevalence 
and can mask large uncertainty for rare events, whereas the RSE remains comparable
across prevalence levels and matches how changes are judged in practice, as 
proportions of the current rate. Below, we derive how the flag rate, precision,
and false omission rate each contribute to $\mathrm{RSE}^2=\operatorname{Var}(\hat\theta)/\theta^2$.

\subsection{Flag rate}
\label{sec:flagrate}
Under Equation~\ref{eq:model}, the flag-rate estimate
has variance $p(1-p)/n$, and its contribution to $\mathrm{RSE}^2$ is (Appendix~\ref{app:variance-components})
\begin{equation}
 V_{\mathrm{flag}}
 =\frac{(\pi-u)^2p(1-p)}{n\theta^2}
 \approx\frac{\pi r}{n\theta}.
 \label{eq:vflag}
\end{equation}

At the base case, approximately 1{,}143 of a million
items are flagged, $V_{\mathrm{flag}}\approx
5.6\times10^{-4}$, an RSE contribution of $\approx2.4\%$. This contribution
falls as $1/\sqrt{n}$ as more traffic is scored.

\subsection{Precision}
\label{sec:precision}
Precision is estimated from the $m_+$ reviewed
flagged items. To examine annotation discrepancies,
let $e_0$ be the probability that a reviewer labels
a true-negative item positive, and $e_1$ the
probability that a true-positive item is labeled negative. We assume
these probabilities are constant across items
and judge-output strata. They describe disagreement
with the annotation protocol, not necessarily
unambiguous mistakes.

The probability of a positive review among
flagged items is then
\begin{equation}
 \tilde\pi=(1-e_1)\pi+e_0(1-\pi).
 \label{eq:ptilde}
\end{equation}
Its contribution to $\mathrm{RSE}^2$ is
(Appendix~\ref{app:variance-components})
\begin{equation}
 V_{\mathrm{prec}}
 =\frac{p^2\tilde\pi(1-\tilde\pi)}
        {m_+\theta^2}
 =\left(\frac{r}{\pi}\right)^2
   \frac{\tilde\pi(1-\tilde\pi)}{m_+},
 \label{eq:vprec}
\end{equation} which reduces to $r^2(1-\pi)/(m_+\pi)$ with accurate annotation.

At the base case, the RSE contribution of precision
is $2.3\%$. For $e_0=10^{-4}$ and $e_1=0.2$, the
expected measured precision $\tilde\pi$ falls from
$0.700$ to approximately $0.560$, and the RSE
contribution rises to $2.5\%$. This shift also
introduces bias (Section~\ref{sec:combine}).

Precision depends on the traffic distribution:
\begin{equation}
 \pi=\frac{\theta r}
           {\theta r+(1-\theta)f}.
 \label{eq:ptheta}
\end{equation}
Holding recall and the false-positive rate fixed,
reducing prevalence from $10^{-3}$ to $10^{-4}$
lowers precision from $0.70$ to approximately
$0.19$. With accurate annotation, the RSE contribution then 
rises from $2.3\%$ to $7.4\%$. Reusing precision estimates 
across periods therefore requires evidence that they remain 
representative.

\subsection{False omission rate}
\label{sec:missed}
The $m_-$ unflagged reviews provide direct evidence
about events the judge misses. Under the same
annotation model, their positive rate is
\begin{equation}
 \tilde u=(1-e_1)u+e_0(1-u),
 \label{eq:utilde}
\end{equation}
so $K_-\sim\mathrm{Bin}(m_-,\tilde u)$.
Its contribution to $\mathrm{RSE}^2$ is (Appendix~\ref{app:variance-components})
\begin{equation}
 V_{\mathrm{miss}}
 =\frac{(1-p)^2\tilde u(1-\tilde u)}
        {m_-\theta^2}.
 \label{eq:vmiss}
\end{equation}
With accurate annotation, $(1-p)u=\theta(1-r)$ gives
\begin{equation}
 V_{\mathrm{miss}}
 =\frac{(1-r)(1-p)(1-u)}{m_-\theta}
 \approx\frac{1-r}{m_-\theta},
 \label{eq:vmissp}
\end{equation}
for $p\ll1$ and $u\ll1$.

At the base case, $1{,}500$ unflagged reviews contain
only $0.3$ events on average and none with
probability approximately $74.1\%$. This term
contributes an RSE of $36.5\%$.
When no event is found, the estimate reduces
to $\hat p\hat\pi$, whose conditional mean is
$\theta r=0.0008$, or $20\%$ below prevalence.
One observed event instead gives $\hat u=1/1{,}500$
and a prevalence estimate of approximately $0.00147$, or $47\%$ above prevalence 
(Appendix~\ref{app:miss-counts}).

These infrequent upward corrections preserve
unbiasedness but produce a strongly skewed sampling
distribution in which the typical week understates prevalence. When $K_-=0$, the plug-in Wald
interval sets the estimated missed-event variance
to zero; its overall coverage is approximately
$26.0\%$ rather than the nominal $95\%$ (Appendix~\ref{app:wald-coverage}).

Accounting for zero-count uncertainty does not
necessarily yield an informative interval.
With accurate annotation, observing zero events in
$1{,}500$ unflagged reviews gives an exact one-sided
95\% upper bound of $0.2\%$ for $u$.
Even with known $p$ and $\pi$, the corresponding
prevalence upper bound is approximately $0.279\%$,
or $2.8$ times the base-case prevalence
(Appendix~\ref{app:zero-count}).
An interval can thus avoid undercoverage yet remain too wide to support a
useful conclusion.

Lower recall and annotation discrepancies in-
crease this contribution. Reducing recall from $0.80$ to $0.72$, with accurate
annotation and the other base-case inputs fixed, raises the RSE from $36.5\%$ to 
$43.2\%$. Starting instead from the setting of Table~\ref{tab:budget}
($e_0=10^{-4}$, $e_1=0.2$, RSE $41.6\%$), increasing
the annotator false-positive rate $e_0$ to $10^{-3}$
raises $\tilde u$ from approximately $2.60\times10^{-4}$
to $1.16\times10^{-3}$ and the RSE to $87.8\%$. Because
true negatives dominate the unflagged sample, annotation
false positives then outnumber correctly labeled events
by approximately six to one (Appendix~\ref{app:miss-sensitivity}).

With accurate annotation, reducing this component
to an RSE of $\varepsilon$ requires approximately
\begin{equation}
  m_-\geq
  \frac{(1-r)(1-p)(1-u)}
       {\theta\varepsilon^2}
  \approx\frac{1-r}{\theta\varepsilon^2}.
  \label{eq:review-size}
 \end{equation}
 At the base case, about $5{,}000$ unflagged reviews
 reduce it to $20\%$, and $20{,}000$ to $10\%$. With
 $5{,}000$ reviews, only about one event is expected and
 none is found with probability about $37\%$, so the
 sampling distribution remains strongly skewed.

\section{How the Uncertainties Combine}
\label{sec:combine}

\subsection{Combined uncertainty for a single period}
We combine the sampling variance contributions
and examine how annotation discrepancies affect
both the variance and bias of a period's estimate.
To first order (Appendix~\ref{app:variance-model})
\begin{equation}
  \mathrm{RSE}^2
  \approx V_{\mathrm{flag}}+V_{\mathrm{prec}}+V_{\mathrm{miss}}.
  \label{eq:var}
 \end{equation}
 The ``Accurate'' columns of Table~\ref{tab:budget} show
 these contributions at the base case. The false omission
 rate accounts for approximately $99.2\%$ of the variance.
 With accurate annotation the
 estimator is unbiased, so its relative root mean squared
 error (RMSE) equals its RSE, $36.6\%$.

Annotation discrepancies affect both the mean and
variance. With $e_0$ and $e_1$ the same in both strata,
\begin{equation}
\begin{aligned}
 \mathbb{E}[\hat\theta]
 &=p\tilde\pi+(1-p)\tilde u\\
 &=(1-e_1)\theta+e_0(1-\theta).
\end{aligned}
\end{equation}
The relative bias is therefore
\begin{equation}
 b=\frac{\mathbb{E}[\hat\theta]-\theta}{\theta}
   =\frac{e_0(1-\theta)}{\theta}-e_1.
 \label{eq:annot}
\end{equation}
At $\theta=10^{-3}$ and $e_1=0.2$, increasing $e_0$ from
$10^{-4}$ to $10^{-3}$ changes the relative bias from
approximately $-10\%$ to $+80\%$. The two annotation
effects can partly offset, so a small net bias does not
necessarily indicate accurate annotation.

The flag-rate contribution must also use the
positive-review rates:
\begin{equation}
 V_{\mathrm{flag}}
 =\frac{(\tilde\pi-\tilde u)^2p(1-p)}{n\theta^2},
 \label{eq:vflagannot}
\end{equation}
which shrinks by $(1-e_0-e_1)^2$; this reflects attenuation,
not improved measurement. With Equations~\ref{eq:vprec}
and~\ref{eq:vmiss},
\begin{equation}
\begin{aligned}
 \mathrm{MSE}_{\mathrm{rel}}
 &:=\frac{\mathbb{E}[(\hat\theta-\theta)^2]}{\theta^2}\\
 &\approx b^2+V_{\mathrm{flag}}+V_{\mathrm{prec}}+V_{\mathrm{miss}},
\end{aligned}
 \label{eq:total}
\end{equation}
and the relative RMSE is $\sqrt{\mathrm{MSE}_{\mathrm{rel}}}$.

\begin{table}[t]
  \centering\small
  \setlength{\tabcolsep}{3.5pt}
  \begin{tabular}{lrrrr}
  \hline
  & \multicolumn{2}{c}{Accurate} & \multicolumn{2}{c}{Discrepant}\\
  Source & Value & Share & Value & Share\\
  \hline
  Flag rate           & $2.4\%$  & $0.4\%$  & $1.9\%$   & $0.2\%$\\
  Precision           & $2.3\%$  & $0.4\%$  & $2.5\%$   & $0.3\%$\\
  False omission rate & $36.5\%$ & $99.2\%$ & $41.6\%$  & $94.0\%$\\
  Annotation bias     & --       & --       & $-10.0\%$ & $5.4\%$\\
  \hline
  Relative RMSE       & $36.6\%$ & $100\%$  & $42.9\%$  & $100\%$\\
  \hline
  \end{tabular}
  \caption{Relative error contributions with accurate annotation and with
  discrepancies. Values are RSEs except the signed bias; shares are of relative MSE.}
  \label{tab:budget}
  \end{table}
 
Comparing the two column groups, annotation discrepancies
raise the false-omission-rate contribution from $36.5\%$
to $41.6\%$, which remains the largest share of MSE.
Increasing $e_0$ further to $10^{-3}$, with $e_1=0.2$,
raises the relative RMSE to approximately $119\%$,
combining a missed-event RSE of $88\%$ with a relative
bias of $+80\%$.

\subsection{Comparisons between periods}
\label{sec:trends}
We next examine how uncertainty in individual estimates affects
comparisons of prevalence between periods.
Let $\Delta=\theta_2-\theta_1$ and
$\hat\Delta=\hat\theta_2-\hat\theta_1$.
Then
\begin{equation}
  \begin{aligned}
   \operatorname{Var}(\hat\Delta)
   ={}&\operatorname{Var}(\hat\theta_1)
      +\operatorname{Var}(\hat\theta_2)\\
   &-2\operatorname{Cov}(\hat\theta_1,\hat\theta_2).
  \end{aligned}
   \label{eq:diffvar}
  \end{equation}
Independent periods with equal variance give
$\mathrm{SE}(\hat\Delta)=\sqrt{2}\,\mathrm{SE}(\hat\theta)$.
Estimates from non-overlapping periods can be treated
as approximately independent when traffic and review
samples are collected separately. Shared reviews or
pooled calibration estimates introduce dependence and
require retaining the covariance term.

At the base case with accurate annotation, each
estimate has an RSE of $36.6\%$. Because $\Delta$ may
be near zero, we scale the difference by prevalence:
for two independent periods with unchanged prevalence,
$\mathrm{SE}(\hat\Delta)\approx51.8\%$ of $\theta$.
As a rough scale comparison, a change would need to be
comparable to prevalence itself ($1.96\times51.8\%\approx100\%$)
to stand out from sampling noise.

Stable annotation error rates do not remove all
distortion. When $e_0$ and $e_1$ are the same in both
periods, the additive offset cancels, but
\begin{equation}
 \mathbb{E}[\hat\Delta]=(1-e_0-e_1)\Delta.
 \label{eq:changebias}
\end{equation}
With $e_1=0.2$ and small $e_0$, a real change is thus
attenuated by about 20\%. If annotation rates change
between periods, apparent changes can arise: at
unchanged $\theta=10^{-3}$, increasing $e_0$ from
$10^{-4}$ to $2\times10^{-4}$ raises the expected
estimate by approximately $10\%$ of $\theta$.

Changes in judge performance can also complicate
comparisons. When no missed events are found, the
estimate reflects only the detected contribution,
approximately $\theta r$. Even if prevalence is
unchanged, a decline in recall from $0.80$ to $0.75$
reduces this contribution by $5\%$ of
$\theta$. Few unflagged reviews give little evidence
that the change came from recall, not prevalence.

\section{Mitigation Approaches}
\label{sec:mitigations}

Because missed events dominate uncertainty, we focus
on approaches that reduce this component or make it
visible. Their usefulness depends on the traffic,
judge, and available review resources.

\subsection{Allocating the review budget}
\label{sec:allocation}

Auxiliary classifiers can concentrate unflagged review
where misses are more likely
\citep{bennett2010online,sabharwal2017good}. If its
errors are not shared with the judge, for example
because it is trained on human labels rather than
judge outputs, it may surface misses that the judge's
own confidence does not reveal.

Partition unflagged items into score-based strata with
population shares $W_h$, event rates $u_h$, review
counts $m_h$, and $K_h$ positive reviews. Under accurate
annotation and representative within-stratum sampling,
\begin{equation}
 \hat u=\sum_h W_h\frac{K_h}{m_h}
 \label{eq:strat-u}
\end{equation}
is unbiased for any allocation that reviews every stratum, so targeting review
changes only the variance. Neyman allocation assigns
reviews in proportion to $W_h\sqrt{u_h(1-u_h)}$,
minimizing variance under equal review costs
\citep{neyman1934two,cochran1977sampling}. In practice,
$u_h$ is estimated from earlier periods. Fixing strata before 
review and guaranteeing each a minimum allocation keeps errors 
in these estimates from introducing bias.

For illustration, suppose the highest-scoring $1\%$ of
unflagged items contains $70\%$ of misses. Allocating
$198$ reviews to this group and $1{,}302$ to the remainder
reduces the missed-event RSE contribution from $36.5\%$
to $22.9\%$, a gain that random review would need about
$2.5$ times as many reviews to match. Expected events
found rise from $0.30$ to $2.85$, and the probability of
finding none falls from $74.1\%$ to $5.7\%$. The gain
shrinks with enrichment: if the top $1\%$ holds $30\%$ of
misses, the same split gives $33.1\%$ 
(Appendix~\ref{app:allocation}).

\subsection{Pooling unflagged reviews over time}
\label{sec:pooling}

Pooling unflagged reviews across periods reduces
sampling variance when the false omission rate
and annotation practices remain stable. We retain
current-period estimates of the flag rate and
precision. With $m_-$ independent reviews per
period, pooling $k$ periods gives
\begin{equation}
 V_{\mathrm{miss}}^{(k)}
 =\frac{V_{\mathrm{miss}}}{k}
 \approx\frac{1-r}{k\,m_-\theta}.
 \label{eq:vmiss-pool}
\end{equation}

At the base case, pooling eight weeks reduces
total RSE from $36.6\%$
to $13.3\%$ and the probability of observing
no missed events from $74.1\%$ to $9.0\%$
(Table~\ref{tab:pooling}).

\begin{table}[t]
\centering\small
\setlength{\tabcolsep}{3pt}
\begin{tabular}{rrrrr}
\hline
Weeks & Reviews & Miss SE & Total SE & $\Pr(K_-=0)$\\
\hline
1 & 1{,}500  & $36.5\%$ & $36.6\%$ & $74.1\%$\\
2 & 3{,}000  & $25.8\%$ & $26.0\%$ & $54.8\%$\\
4 & 6{,}000  & $18.2\%$ & $18.5\%$ & $30.1\%$\\
8 & 12{,}000 & $12.9\%$ & $13.3\%$ & $9.0\%$\\
\hline
\end{tabular}
\caption{Pooling $1{,}500$ unflagged reviews per week;
$K_-$ counts events in the pooled reviews.}
\label{tab:pooling}
\end{table}

When rates change, the pooled estimator has bias
\begin{equation}
 \mathbb{E}[\hat\theta_t]-\theta_t=(1-p_t)(\bar u_t-u_t),
 \label{eq:poolbias}
\end{equation}
where $\bar u_t$ is the window-average false omission rate.
For example, if recall falls from $0.80$ to $0.75$ this
week, the flag rate drops at once but the pooled miss rate
lags, so the estimate is $4.4\%$ too low despite unchanged
prevalence. Rolling windows also share reviews,
so comparisons should use non-overlapping windows or retain
the covariance in Equation~\ref{eq:diffvar}. Report current-week
reviews and events found alongside pooled results, and reset
the window after judge, prompt, or policy changes.

\subsection{Intervals for sparse counts}
Intervals should account for uncertainty in the flag rate, precision, and false omission
rate, including when unflagged review finds no events. We evaluate a hybrid interval
that combines Jeffreys draws for the two review rates with a parametric draw
for the flag rate. For precision
and the false omission rate, we draw from
$\mathrm{Beta}(K_\pm+\frac12,m_\pm-K_\pm+\frac12)$
for the corresponding group \citep{brown2001interval};
this distribution retains uncertainty even when no positive label
is observed. In each draw, we also sample a flag count from
$\mathrm{Bin}(n,\hat p)$ and recompute prevalence. The
interval spans the $2.5$th to $97.5$th percentiles of
the resulting draws; we assess its frequentist coverage
by simulation (Appendix~\ref{app:bootstrap}).

At the base case, this Jeffreys-based hybrid achieves $96.5\%$ coverage, compared with about
$26\%$ for both the plug-in Wald interval and a percentile
bootstrap, which resamples a zero count as zero. Its
median width, however, is $1.73\theta$. Pooling eight
weeks of unflagged reviews narrows it to $0.53\theta$ with 
$94.0\%$ coverage (Table~\ref{tab:bootstrap}).

\subsection{Other practices}
\label{sec:other}
Because unflagged positives are rare, verifying each
with a second reviewer is cheap and reduces $e_0$;
blinding reviewers to judge decisions limits anchoring,
and tracking disagreement by stratum checks that error
rates are constant. Raising recall reduces missed-event
uncertainty directly, candidate approaches include task framing
\citep{rabbani2026fact}, prompt optimization
\citep{yang2024optimizers}, specialized evaluators
\citep{kim2024prometheus}, or multi-agent evaluation
\citep{chan2024chateval}. Finally, refusals, parse failures, and
truncation are unlikely to be random; dropping them can
bias prevalence downward, so they should be reviewed
as a separate stratum.

\section{Conclusion}
LLM judges can score large volumes of traffic, yet
prevalence estimates remain uncertain when human review
rarely finds the events the judge misses. In our
illustrative base case, this term accounts for over
$99\%$ of sampling variance, giving an RSE of $37\%$
despite a million scored items; annotation discrepancies
add bias, and changes in annotation or recall can mimic
trends. Intervals that ignore unseen misses undercover,
while those that account for them can remain wide.

Directing review toward likely misses, pooling reviews
across stable weeks, and using sparse-count intervals
reduce this uncertainty or make it visible. Reporting the 
number of missed events found alongside each
estimate helps practitioners size review budgets and
judge whether a reported change supports an operational
decision.

\section*{Limitations}
Our results come from an illustrative base case rather
than production data; specific percentages depend on
the assumed parameters. The analysis uses binary labels,
independent binomial samples, and first-order variance
approximations. We target superpopulation prevalence; inference about the
realized batch, or designs that review every flagged item
when $D<m_+$, would require a finite-population analysis. 
The annotation model assumes fixed error rates
across items and strata, so it does not capture
item-dependent ambiguity, correlated reviewer judgments,
or anchoring on the judge's decision. The allocation gains
assume a known enrichment of misses among high-scoring
items, and pooling assumes stable rates across the window.

\section*{Ethical Considerations}
This paper uses illustrative calculations and does not
involve proprietary traffic, personal data, or human
annotation. Event labels are defined by a specified policy
and adjudication protocol; disagreement with those labels
may reflect reasonable differences in interpretation.

Uncertainty in a prevalence estimate should not be read as
evidence that harm is absent, that an apparent increase can
be dismissed, or that an apparent decrease reflects real
improvement. Because most weeks find no missed events, the
typical weekly estimate understates prevalence; reporting
uncertainty alongside it helps communicate what the evidence
supports. Targeted review and second-reviewer verification
increase reviewers' exposure to harmful content and should
be paired with appropriate support. Aggregate estimates may
also obscure differences across user groups, languages, or
policy categories not examined here.

\bibliography{custom}

\appendix
\section{Variance Derivation and Sparse-Count Bounds}
\label{app:variance}

\subsection{Variance under independent sampling}
\label{app:variance-model}

Write the estimator as
$\hat\theta=g(\hat p,\hat\pi,\hat u)$, where
\[
 g(p,\pi,u)=p\pi+(1-p)u.
\]
With accurate annotation, its partial derivatives
at the population values are
\[
 \frac{\partial g}{\partial p}=\pi-u,\qquad
 \frac{\partial g}{\partial\pi}=p,\qquad
 \frac{\partial g}{\partial u}=1-p.
\]
Under the independent sampling model in
Equation~\ref{eq:model}, the first-order
variance approximation is
\begin{equation}
\begin{aligned}
 \operatorname{Var}(\hat\theta)\approx{}&
 (\pi-u)^2\frac{p(1-p)}{n}\\
 &+p^2\frac{\pi(1-\pi)}{m_+}\\
 &+(1-p)^2\frac{u(1-u)}{m_-}.
\end{aligned}
 \label{eq:deltavar}
\end{equation}
Dividing by $\theta^2$ gives the relative
variance contributions used in the main text.

An exact variance expression is also available
under independence. Let
\[
\begin{aligned}
 a&=\mathbb{E}[\hat\pi],&
 c&=\mathbb{E}[\hat u],\\
 v_p&=\operatorname{Var}(\hat p),&
 v_\pi&=\operatorname{Var}(\hat\pi),&
 v_u&=\operatorname{Var}(\hat u).
\end{aligned}
\]
Conditioning on $\hat p$ gives
\[
\begin{aligned}
 \mathbb{E}[\hat\theta\mid\hat p]
   &=c+(a-c)\hat p,\\
 \operatorname{Var}(\hat\theta\mid\hat p)
   &=\hat p^2v_\pi+(1-\hat p)^2v_u.
\end{aligned}
\]
The law of total variance therefore yields
\begin{equation}
\begin{aligned}
 \operatorname{Var}(\hat\theta)
 ={}&(a-c)^2v_p+p^2v_\pi+(1-p)^2v_u\\
    &+v_p(v_\pi+v_u).
\end{aligned}
 \label{eq:exactvar}
\end{equation}
The final term is omitted by the first-order
approximation. At the base case with accurate
annotation, it contributes approximately
$4.8\times10^{-7}$ to relative variance,
compared with approximately $0.1343$ from
the first-order terms. Its effect on the
reported standard errors is negligible.

With annotation discrepancies,
$a=\tilde\pi$, $c=\tilde u$,
$v_\pi=\tilde\pi(1-\tilde\pi)/m_+$, and
$v_u=\tilde u(1-\tilde u)/m_-$.
Equation~\ref{eq:exactvar} continues to apply
under the stated independence assumptions.
It describes variance around the estimator's
mean.

\subsection{Individual variance contributions}
\label{app:variance-components}

\paragraph{Flag rate.}
With accurate annotation,
\[
 V_{\mathrm{flag}}
 =\frac{(\pi-u)^2p(1-p)}{n\theta^2}.
\]
When $u\ll\pi$ and $p\ll1$, substituting
$p\pi=\theta r$ gives
\[
 V_{\mathrm{flag}}
 \approx\frac{\pi^2p}{n\theta^2}
 =\frac{\pi r}{n\theta}.
\]
With annotation discrepancies, the coefficient
$\pi-u$ becomes $\tilde\pi-\tilde u$.
Under common error rates in both strata,
\[
 \tilde\pi-\tilde u
 =(1-e_0-e_1)(\pi-u).
\]
Thus the flag-rate variance contribution is
multiplied by $(1-e_0-e_1)^2$. This reduction
does not imply improved measurement, since
annotation discrepancies also introduce bias
and change the review-sampling terms.

\paragraph{Precision.}
Using $p=\theta r/\pi$ gives
\[
 V_{\mathrm{prec}}
 =\frac{p^2\pi(1-\pi)}{m_+\theta^2}
 =\frac{r^2(1-\pi)}{m_+\pi}.
\]
With annotation discrepancies, the binomial
variance factor $\pi(1-\pi)$ is replaced by
$\tilde\pi(1-\tilde\pi)$, yielding
Equation~\ref{eq:vprec}.

\paragraph{False omission rate.}
With accurate annotation,
\begin{equation}
\begin{aligned}
 V_{\mathrm{miss}}
 &=\frac{(1-p)^2u(1-u)}{m_-\theta^2}\\
 &=\frac{(1-r)(1-p)(1-u)}{m_-\theta},
\end{aligned}
\end{equation}
where the second line uses
$(1-p)u=\theta(1-r)$.
For small $p$ and $u$,
\[
 V_{\mathrm{miss}}\approx
 \frac{1-r}{m_-\theta}.
\]
At the base case, the unapproximated
contribution is approximately $0.1332$ and
the rare-event approximation gives $0.1333$,
both corresponding to a relative standard
error of about $36.5\%$.
With annotation discrepancies, replace
$u(1-u)$ by $\tilde u(1-\tilde u)$ as in
Equation~\ref{eq:vmiss}.

\subsection{Bounds after zero observed events}
\label{app:zero-count}

Suppose annotation is accurate and
$K_-\sim\mathrm{Bin}(m_-,u)$.
After observing $K_-=0$, the exact one-sided
$(1-\alpha)$ Clopper--Pearson upper confidence
bound is
\begin{equation}
 u_U=1-\alpha^{1/m_-},
 \label{eq:zero-upper}
\end{equation}
obtained by solving
$\Pr_u(K_-=0)=(1-u)^{m_-}=\alpha$
\citep{clopper1934use}.
For large $m_-$,
$u_U\approx-\log(\alpha)/m_-$.

With $m_-=1{,}500$, the one-sided 95\% upper
bound is approximately $0.001995$.
The upper endpoint of an equal-tailed 95\%
interval instead uses $\alpha=0.025$,
giving approximately $0.002456$.
These are about $10$ and $12$ times the
base-case false omission rate of $0.0002002$,
respectively.

If $p$ and $\pi$ were known, these bounds
would imply a prevalence upper bound
\[
 \theta_U=p\pi+(1-p)u_U.
\]
At the base case, the two choices give
approximately $0.00279$ and $0.00325$,
respectively, or $2.8$ and $3.3$ times
the true prevalence.

\section{Worked Examples for Unflagged Review}
\label{app:fornumbers}

This appendix gives the calculations supporting
Section~\ref{sec:missed}. Unless stated otherwise,
we use the base-case parameters and accurate
annotation.

\subsection{Zero and one observed event}
\label{app:miss-counts}

The false omission rate is
$u\approx2.0023\times10^{-4}$. With
$m_-=1{,}500$, the expected number of events
in the unflagged review sample is
\[
 \mathbb{E}[K_-]=m_-u\approx0.3003.
\]
The probabilities of observing zero or
one event are
\begin{equation}
\begin{aligned}
 \Pr(K_-=0)&=(1-u)^{1500}\approx0.7405,\\
 \Pr(K_-=1)&=1500u(1-u)^{1499}\approx0.2225.
\end{aligned}
\end{equation}
The probability of observing two or more
events is approximately $0.0370$.

Under the independent sampling model,
conditioning on $K_-=k$ gives
\begin{equation}
 \mathbb{E}[\hat\theta\mid K_-=k]
 =p\pi+(1-p)\frac{k}{m_-}.
 \label{eq:conditional-estimate}
\end{equation}
When $k=0$, this mean is
$p\pi=\theta r=0.0008$, or $20\%$ below
$\theta=0.001$. When $k=1$, it becomes
\[
 0.0008+\frac{1-0.001142857}{1500}
 \approx0.001466,
\]
approximately $47\%$ above the true prevalence.

\subsection{Coverage of the plug-in Wald interval}
\label{app:wald-coverage}

Consider the interval
\[
 I=\left[
 \hat\theta-1.96\sqrt{\hat V},
 \hat\theta+1.96\sqrt{\hat V}
 \right],
\]
where the plug-in variance estimate is
\begin{equation}
\begin{aligned}
 \hat V={}&
 (\hat\pi-\hat u)^2
 \frac{\hat p(1-\hat p)}{n}\\
 &+\hat p^2
 \frac{\hat\pi(1-\hat\pi)}{m_+}\\
 &+(1-\hat p)^2
 \frac{\hat u(1-\hat u)}{m_-}.
\end{aligned}
 \label{eq:wald-plugin}
\end{equation}

When $K_-=0$, the last variance term
vanishes. Substituting $p$ and $\pi$ for
their estimates gives a margin of approximately
$6.52\times10^{-5}$ around $0.0008$.
The resulting upper endpoint, approximately
$0.000865$, is below the true prevalence
of $0.001$. This substitution illustrates
the behavior; actual coverage also depends
on variation in $D$ and $K_+$.

Let
$C_k=\Pr(\theta\in I\mid K_-=k)$.
Numerically summing over the independent
binomial distributions of $D$ and $K_+$
gives $C_0\approx0.0000786$. Averaged over
positive values of $K_-$, conditional
coverage is approximately $0.99994$.
Overall coverage is
\begin{equation}
\begin{aligned}
 \Pr(\theta\in I)
 &=\sum_{k=0}^{m_-}\Pr(K_-=k)C_k\\
 &\approx0.25950.
\end{aligned}
\end{equation}
For this calculation, $K_+$ ranges from
0 to 500 and $K_-$ from 0 to $1{,}500$.
Summation over $D$ uses counts from
800 to $1{,}500$, with omitted binomial
probability below $7\times10^{-23}$.

Thus, the nominal 95\% interval covers
the true prevalence in approximately
$26.0\%$ of repeated samples under this
configuration. Coverage is nearly zero
when no missed event is observed, which
occurs in approximately $74.1\%$ of samples.

\subsection{Sensitivity to recall and annotation}
\label{app:miss-sensitivity}

Table~\ref{tab:forsens} evaluates
Equation~\ref{eq:vmiss} while changing recall
or annotation error rates. In the recall
comparison, $\theta$, $\pi$, $n$, and
$m_\pm$ remain fixed, and $p$ and $u$
are recomputed. This comparison therefore
does not hold the false-positive rate
fixed.

\begin{table}[t]
\centering\small
\setlength{\tabcolsep}{3pt}
\begin{tabular}{lrr}
\hline
Setting & $\tilde u$ & RSE\\
\hline
Accurate annotation
 & $2.00\times10^{-4}$ & $36.5\%$\\
Recall $r=0.72$
 & $2.80\times10^{-4}$ & $43.2\%$\\
$e_0=10^{-4}$, $e_1=0.2$
 & $2.60\times10^{-4}$ & $41.6\%$\\
$e_0=10^{-3}$, $e_1=0.2$
 & $1.16\times10^{-3}$ & $87.8\%$\\
\hline
\end{tabular}
\caption{False-omission-rate uncertainty.
RSE is $\sqrt{V_{\mathrm{miss}}}$.
The first two rows assume accurate annotation;
the last two retain base-case recall $r=0.80$.
Other inputs remain at their base values.}
\label{tab:forsens}
\end{table}

With annotation discrepancies, the expected
counts of correctly labeled events and
annotation false positives in unflagged
review are, respectively,
\[
 m_-(1-e_1)u
 \quad\text{and}\quad
 m_-e_0(1-u).
\]
With $m_-=1{,}500$ and $e_1=0.2$, the expected
number of correctly labeled events is approximately
$0.240$. Increasing $e_0$ from $10^{-4}$
to $10^{-3}$ raises the expected number of
annotation false positives from approximately
$0.150$ to $1.500$. At the higher rate,
annotation false positives are about $6.24$
times as frequent as correctly labeled events.
This increases both the expected measured false
omission rate and its sampling variance.

\section{Stratifying Unflagged Review}
\label{app:allocation}

\subsection{Auxiliary signals and strata}
\label{app:allocation-signals}

The main judge determines which items enter
the unflagged population. A separate, low-cost
classifier assigns these items scores in $[0,1]$;
the scores need not be calibrated probabilities.
An optional high-recall LLM filter can use the
same policy definition with a more permissive
instruction, such as: ``Identify items that
could plausibly satisfy the policy and warrant
human review.''

The auxiliary signals guide sampling rather
than supply reference labels. A separate model
or prompt may reveal errors that the main
judge's own confidence score does not expose,
but this benefit must be checked empirically.
Additional LLM filtering also adds inference
cost. Scores can be divided into a small number
of bins, with disagreements between classifiers
forming additional strata where useful.
Strata and thresholds are fixed before the
evaluation reviews are collected.

\subsection{Allocation and illustrative gains}
\label{app:allocation-variance}

For fixed positive review counts, accurate
annotation, known population weights, and
independent binomial sampling within strata,
\begin{equation}
 \operatorname{Var}(\hat u)
 =\sum_h\frac{W_h^2S_h^2}{m_h},
 \qquad S_h^2=u_h(1-u_h).
 \label{eq:strat-u-var}
\end{equation}
For equal review costs and $\sum_hm_h=m_-$,
the unconstrained Neyman allocation is
\begin{equation}
\begin{aligned}
 m_h&=m_-\frac{W_hS_h}{\sum_jW_jS_j},\\
 \operatorname{Var}(\hat u)
 &=\frac{(\sum_hW_hS_h)^2}{m_-}.
\end{aligned}
 \label{eq:neyman}
\end{equation}

In the main-text illustration, let $W_1=0.01$
and suppose this stratum contains $70\%$ of
misses. Then
\[
\begin{aligned}
 u_1&=\frac{0.70u}{0.01}\approx0.0140,\\
 u_2&=\frac{0.30u}{0.99}\approx6.07\times10^{-5}.
\end{aligned}
\]
With $198$ and $1{,}302$ reviews, respectively,
\[
\begin{aligned}
 \mathbb{E}[K_1+K_2]&\approx2.85,\\
 \Pr(K_1=K_2=0)&\approx0.0565.
\end{aligned}
\]
The missed-event RSE is
$22.9\%$, compared with $36.5\%$ under random
review. 

\section{Interval Construction with Sparse Reviews}
\label{app:bootstrap}

\paragraph{Percentile bootstrap.}
The bootstrap resamples observed data and
recomputes $\hat\theta$; the percentile interval
uses the $2.5$th and $97.5$th percentiles of
these estimates
\citep{efron1979bootstrap,efron1994introduction}.
Under the independent-binomial model evaluated
here, traffic and the two review samples are
resampled separately. When $K_-=0$, every
resample also has zero missed events. The
interval therefore omits uncertainty about
unseen misses and can substantially undercover.

\paragraph{Jeffreys-based hybrid interval.}
For each iteration, independently draw
\[
\begin{aligned}
 D^*&\sim\mathrm{Bin}(n,\hat p),\\
 p^*&=D^*/n,\\
 \pi^*&\sim\mathrm{Beta}
 (K_++\tfrac12,m_+-K_++\tfrac12),\\
 u^*&\sim\mathrm{Beta}
 (K_-+\tfrac12,m_--K_-+\tfrac12).
\end{aligned}
\]
Then compute
\[
 \theta^*=p^*\pi^*+(1-p^*)u^*
\]
and take its $2.5$th and $97.5$th percentiles.
The beta draws are Jeffreys posterior draws
for binomial rates \citep{brown2001interval}.
Unlike ordinary
resampling, it retains uncertainty in $u$
after a zero count.

We simulate $4{,}000$ independent periods
under Equation~\ref{eq:model} with accurate
annotation, $n=10^6$, $m_+=500$, and other
parameters at their base-case values, varying
only $m_-$. For each period, we construct both
intervals from $2{,}000$ draws. Coverage is the
fraction of periods whose interval contains
$\theta$, with Monte Carlo standard errors below
$0.8$ percentage points. Width is the median
of the interval length divided by $\theta$.

\begin{table}[t]
\centering\small

\setlength{\tabcolsep}{4pt}
\begin{tabular}{rrrrr}
\hline
& \multicolumn{2}{c}{Percentile}
& \multicolumn{2}{c}{Hybrid}\\
$m_-$ & Cover. & Width & Cover. & Width\\
\hline
1{,}500  & $25.9\%$ & $0.13$ & $96.5\%$ & $1.73$\\
6{,}000  & $69.0\%$ & $0.59$ & $96.9\%$ & $0.78$\\
12{,}000 & $89.3\%$ & $0.47$ & $94.0\%$ & $0.53$\\
\hline
\end{tabular}
\caption{Coverage and median width, relative to
$\theta$, of nominal 95\% intervals at the base
case with accurate annotation.}
\label{tab:bootstrap}
\end{table}

Table~\ref{tab:bootstrap} reports the results.
Percentile-bootstrap coverage is approximately
$1-\Pr(K_-=0)$, because the interval almost always
covers $\theta$ when a missed event is observed
and almost never when none is. It therefore
rises with review size, from $25.9\%$ at
$m_-=1{,}500$ to $89.3\%$ at $m_-=12{,}000$, but
remains below $95\%$ in all three configurations.
Hybrid coverage ranges from $94.0\%$ to $96.9\%$,
with wider intervals. The results distinguish
improved coverage from precise estimation: at
$m_-=1{,}500$, the hybrid median width remains
$1.73\theta$, consistent with the zero-count
bound in Appendix~\ref{app:zero-count}.

\end{document}